\documentclass[journal]{IEEEtran}
\usepackage{cite}
\usepackage{amsmath,amssymb}
\usepackage{graphicx,booktabs,multirow,pifont}

\newcommand{\cmark}{\ding{51}}
\newcommand{\xmark}{\ding{55}}

\usepackage[hidelinks,bookmarksnumbered]{hyperref}
\usepackage{orcidlink}
\usepackage[capitalise,noabbrev,nameinlink]{cleveref}

\crefname{figure}{Fig.}{Figs.}
\crefname{table}{Table}{Tables}
\title{Beyond the Cover: Motion Alignment\\Meets Reference-Guided Refinement\\for Live Photo Enhancement}
\author{
Wenrui~Li\orcidlink{0000-0002-2393-9016},
~\IEEEmembership{Member,~IEEE},
Zitong~Hu,
Boyun~Li,
Yeyu~Chai,\\
Jiantao~Zhou\orcidlink{0000-0002-6015-2618},
~\IEEEmembership{Senior~Member,~IEEE},
and Xiaopeng~Fan\orcidlink{0000-0002-9660-3636},
~\IEEEmembership{Senior~Member,~IEEE}%
\thanks{Wenrui Li, Zitong Hu, and Yeyu Chai are with
the Faculty of Computing, Harbin Institute of Technology,
Harbin 150001, China
(e-mail: liwr@hit.edu.cn;
huzitong2003@163.com;
23s136130@stu.hit.edu.cn).}%
\thanks{Boyun Li and Jiantao Zhou are with the
University of Macau, Avenida da Universidade,
Taipa, Macau, China
(e-mail: liboyun.gm@gmail.com;
jtzhou@um.edu.mo).}%
\thanks{Xiaopeng Fan is with the Faculty of Computing,
Harbin Institute of Technology, Harbin 150001, China,
also with Harbin Institute of Technology Suzhou
Research Institute, Suzhou 215000, China, and also
with Peng Cheng Laboratory, Shenzhen 518000, China
(e-mail: fxp@hit.edu.cn).}%
}

\hypersetup{
    pdftitle={Beyond the Cover: Motion Alignment Meets Reference-Guided Refinement for Live Photo Enhancement},
    pdfauthor={Wenrui Li, Zitong Hu, Boyun Li, Yeyu Chai, Jiantao Zhou, Xiaopeng Fan}
}

\begin{document}
\maketitle
\begin{abstract}
A Live Photo captures both a high-quality cover photo and a short video clip, preserving fleeting moments and allowing users to select their preferred frame as the cover. However, real-time processing constraints and compression often degrade the spatial details and color quality of video frames. Restoring a reselected frame as a high-quality cover therefore requires both texture reconstruction and photometric enhancement. This task faces two major challenges. First, inter-frame motion and spatial discrepancies between the reference image and target frame hinder the effective aggregation of complementary details. Second, photometric differences between the original cover and target frame complicate intensity adjustment and color correction. To address these challenges, we propose a Motion-aware Reference Refinement Network (LiveMoRe) for Live Photo enhancement. Specifically, a multi-scale temporal alignment and fusion module aligns neighboring frames through coarse-to-fine motion estimation and deformable sampling. A reference texture aggregation module refines local correspondences for detail transfer, followed by HVI-based dual-branch modulation for intensity and color correction. Furthermore, we construct LiveSpectrum-1.6K, a real-world Live Photo dataset comprising 1,605 Live Photos captured across multiple smartphone models, diverse scenes, camera and object motions, and varying lighting conditions from daytime to nighttime. Extensive comparisons with existing super-resolution methods demonstrate the effectiveness of LiveMoRe in restoring high-quality cover frames under real-world capture conditions. Code is available at \url{https://github.com/huzit123/LiveMoRe/}.
\end{abstract}

\begin{figure}[t]
    \centering
    \includegraphics[width=\linewidth]{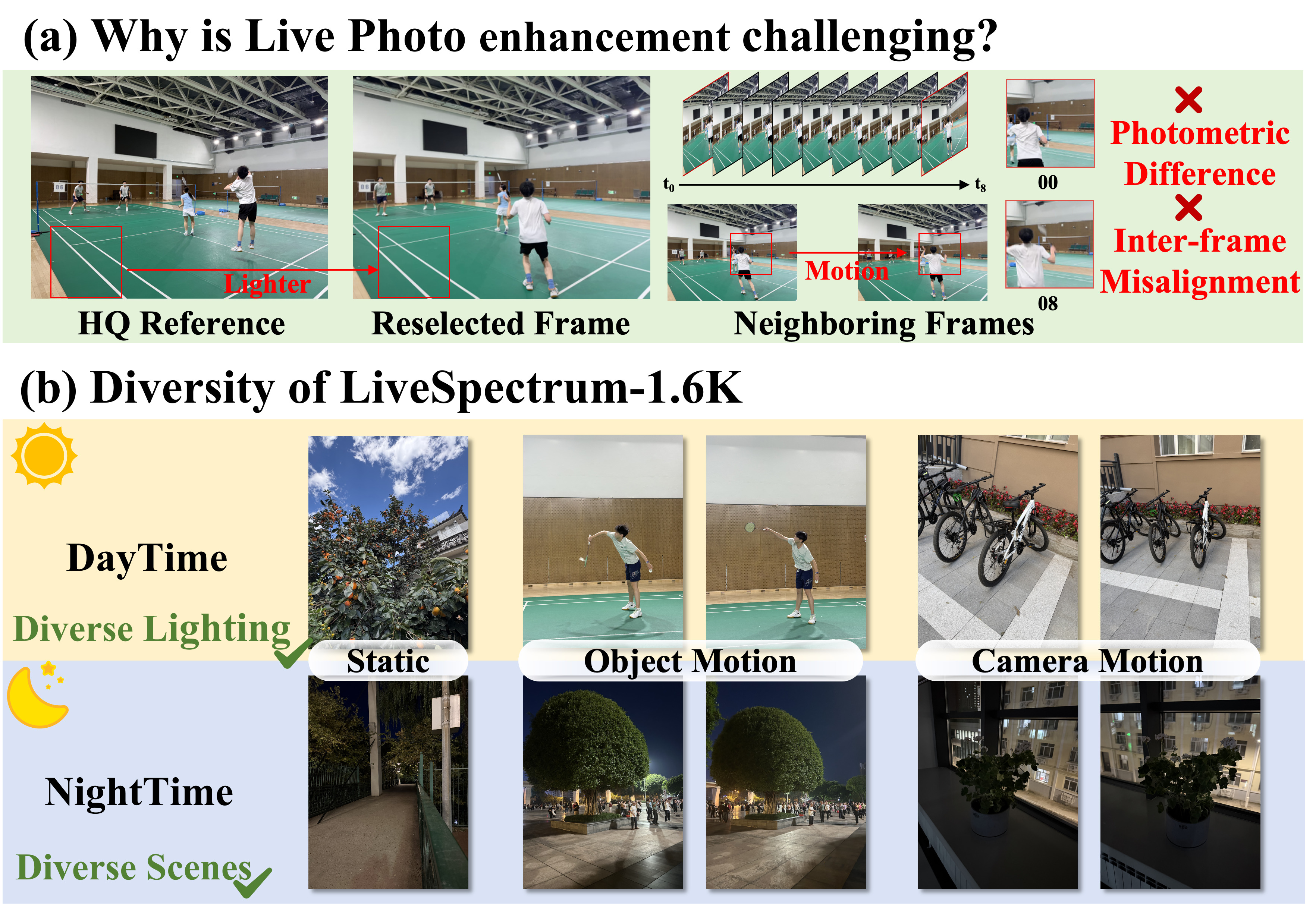}
    \caption{Overview of Live Photo enhancement. (a) Inter-frame motion and photometric differences between the reference and reselected frame. (b) Diversity of LiveSpectrum-1.6K across lighting conditions, scene content, and motion patterns.}
    \label{fig:teaser}
\end{figure}

\section{Introduction}
\label{sec:intro}
Live Photos extend conventional mobile photography by capturing a high-quality still image alongside a short video clip around the shutter moment. This format preserves the temporal dynamics of a scene and allows users to reselect a preferred frame that better captures a desired expression moment. However, the still image and video frames are generated through distinct imaging pipelines. The still image benefits from advanced computational photography techniques, while video frames are processed under strict latency constraints. Consequently, reselected video frames often exhibit lower spatial resolution, missing texture details, limited dynamic range, and inconsistent colors compared with the original cover image. Such quality discrepancies limit the practical value of frame reselection and prevent users from exploiting the flexibility of Live Photos. 

Existing image restoration methods provide useful foundations for this task. The Single-image super-resolution methods~\cite{liang2021swinir,chen2023activating} recover fine details from individual frames, while video super-resolution methods~\cite{chan2021basicvsr,chan2022basicvsr++} exploit complementary information across neighboring frames. Reference-based super-resolution methods~\cite{yang2020learning,cao2022reference} further leverage high-quality images to guide texture reconstruction. LiveMoments~\cite{xue2026livemoments} employs reference-guided diffusion with motion-aware alignment, whereas Live2K~\cite{lou2026perceiving} introduces a unified framework integrating temporal fusion, color enhancement, and reference texture transfer. Despite these advances, complex motion still challenges reliable temporal aggregation, while local spatial mismatches and photometric differences complicate accurate reference guidance. Moreover, existing benchmarks do not fully capture diverse real-world conditions. As shown in \cref{fig:teaser}(a), reselected video frames often exhibit lower spatial resolution, missing texture details, and photometric inconsistencies. In particular, Live2K primarily contains daytime scenes. These limitations motivate the development of more robust enhancement methods and a comprehensive dataset covering diverse scenes, static and dynamic content, and illumination variations from daytime to nighttime.

Despite recent advances, Live Photo enhancement remains challenging due to the coupled geometric and photometric
discrepancies among video frames and the high-quality reference image. First, neighboring video frames contain complementary details, but camera and object motion introduce spatial displacements. Directly fusing misaligned features may introduce ghosting artifacts and blurred structures, compromising the target representation for subsequent reference matching. Second, although the original cover provides rich texture details, viewpoint changes and object motion often lead to local spatial discrepancies between the reference and target frames. Coarse region-level retrieval cannot fully resolve these discrepancies, potentially introducing irrelevant textures and structural distortions during reference transfer. Third, even with accurate spatial correspondence, differences in exposure, illumination, and color responses between the reference and target frames can lead to inconsistent brightness and color appearance after feature fusion. These challenges are closely related, as reliable temporal aggregation establishes a stable target representation, precise reference correspondence facilitates detail transfer, and adaptive photometric correction ensures consistent visual appearance. 
 
To address these challenges, we propose a Motion-aware Reference Refinement Network (LiveMoRe) that progressively
improves temporal alignment, reference correspondence, and photometric consistency for Live Photo enhancement. Specifically, we develop a Multi-scale Temporal Alignment and Fusion (MTAF) module that combines coarse-to-fine motion estimation with deformable sampling refinement. MTAF aligns neighboring frames and adaptively aggregates complementary information to construct a reliable target representation for subsequent reference retrieval. Based on this representation, we introduce a Reference Texture Aggregation (RTA) module that performs window-level reference retrieval followed by local correspondence refinement. Learned sampling offsets adjust the reference sampling positions within retrieved regions, reducing local spatial discrepancies that coarse retrieval alone cannot resolve. Finally, we develop an HVI-conditioned Dual-branch Photometric Modulation (HDPM) module to adapt the appearance of the fused features after reference texture transfer. HDPM separates intensity adjustment from color correction through target-conditioned intensity modulation and spatially gated reference-guided color modulation. By progressively refining temporal and reference correspondences before photometric adaptation, LiveMoRe provides a coherent framework for recovering fine textures and consistent appearance in reselected Live Photo frames. Our main contributions can be summarized as:
\begin{itemize}
    \item We propose a Motion-aware Reference Refinement Network (LiveMoRe) for Live Photo enhancement. It employs coarse-to-fine motion alignment and deformable sampling refinement to establish reliable inter-frame correspondences and aggregate complementary details.

    \item We develop a reference refinement and photometric modulation strategy that improves texture transfer and appearance consistency. Specifically, local sampling refinement enhances the spatial correspondence of retrieved reference textures, while HVI-conditioned dual-branch modulation adaptively adjusts intensity and color using spatially gated reference guidance.

    \item We construct LiveSpectrum-1.6K, a real-world Live Photo dataset comprising 1,605 samples across diverse scenes, motion conditions, smartphone models, and daytime and nighttime illumination. Extensive experiments on LiveSpectrum-1.6K and Live2K demonstrate the effectiveness of LiveMoRe in Live Photo enhancement.
\end{itemize}

\section{Related Work}
\label{sec:related_work}

\subsection{Image Super-Resolution}

Single-image super-resolution reconstructs high-resolution
details from a single low-resolution image. CNNs and
Transformers use dense
connections~\cite{lim2017enhanced,zhang2018residual}
and attention~\cite{liang2021swinir,chen2023activating}.
Real-world methods explore high-order degradation
modeling~\cite{wang2021real}, learned data
generation~\cite{peng2025towards}, pretrained diffusion
priors~\cite{wang2024exploiting,wu2024seesr}, and efficient
gradient-aware reconstruction~\cite{peng2026efficient}.
Infrared image super-resolution has also been studied
using contourlet representations~\cite{li2024contourlet},
gradient-guided diffusion~\cite{li2025difiisr}, and
degradation-aware restoration~\cite{liu2026degradation}.
These single-image methods cannot directly exploit
neighboring frames or the high-quality cover photo
in a Live Photo.

Multi-image super-resolution aggregates complementary
observations from video or burst frames. Video methods
use deformable alignment and attention-based
fusion~\cite{wang2019edvr}, or feature propagation
and motion
alignment~\cite{chan2021basicvsr,chan2022basicvsr++}.
Burst methods exploit optical flow
alignment~\cite{bhat2021deep}, inter-frame feature exchange,
and multi-scale
fusion~\cite{dudhane2022burst,dudhane2023burstormer}.
QMambaBSR~\cite{di2025qmambabsr} further explores
query-based state-space modeling with adaptive upsampling
for burst reconstruction.
Li et al.~\cite{li2026taskuncertainty} study
task-uncertainty-aware video restoration under
time-varying unknown degradations.
Related work on infrared--visible video fusion also
addresses drift resilience and temporal
consistency~\cite{li2026drfusion}.
Accurate inter-frame correspondences are central
to detail recovery.

Reference-based super-resolution transfers textures
through feature matching~\cite{zhang2019image}
and attention~\cite{yang2020learning}.
Later methods refine
correspondences~\cite{jiang2021robust}
and texture aggregation~\cite{cao2022reference}.
Reference guidance also supports diffusion
restoration~\cite{guo2024refir} and video
SR~\cite{lee2022reference,kim2023efficient}.
In hyperspectral imaging, Hipandas uses a high-resolution
panchromatic image for joint denoising and
SR~\cite{xu2025hipandas}.
Related research on image fusion explores robust
representations and source-aware information
preservation~\cite{li2026unifusion}, which are also
relevant to combining complementary observations
in reference-guided restoration.
Our method refines local correspondences within retrieved
reference windows and fuses aligned reference
and temporal features.

\subsection{Live Photo Restoration}

Recent studies directly address the restoration of
reselected cover frames in Live Photos.
Lou et al.~\cite{lou2026perceiving} formulate the cover
frame reselection and enhancement task, construct the
Live2K dataset, and introduce LPENet as a unified baseline.
LPENet fuses neighboring-frame information through temporal
and spatial attention, then applies reference-guided color
modulation followed by texture transfer.
Xue et al.~\cite{xue2026livemoments} propose LiveMoments,
a reference-guided diffusion framework that takes the
reselected frame and the original high-quality cover photo
as inputs. It handles motion misalignment at both the
latent and image levels.
Our method further refines inter-frame motion
correspondences and local alignment within reference
windows, then modulates intensity and color after
texture fusion. We also construct LiveSpectrum-1.6K
to cover multiple devices, motion scenarios,
and daytime and nighttime lighting.
\section{LiveSpectrum-1.6K Dataset}

Live Photo enhancement requires recovering fine details and correcting photometric differences in reselected video frames. However, camera motion, object motion, and illumination variations introduce diverse degradation patterns in real-world recordings. To support evaluation under these conditions, we construct \textbf{LiveSpectrum-1.6K}, a real-world dataset comprising 1,605 Live Photos captured using the iPhone 16 Pro, iPhone 17, Xiaomi 14, Redmi K70, and other smartphone models. The dataset covers diverse scenes, ranging from static buildings and natural landscapes to dynamic activities. It also includes recordings with camera movement, viewpoint changes, and varying illumination conditions from daytime to nighttime.

\noindent\textbf{Data Construction.}
We organize 1,605 Live Photos into 535 groups, each containing three recordings of the same scene with variations in viewpoint, distance, or composition. A random cyclic assignment generates three samples per group. Each sample uses one recording's video as the low-quality input, its cover photo for supervision, and another recording's cover as the high-quality reference (Ref). This cross-recording assignment avoids direct ground-truth leakage while introducing realistic spatial discrepancies between the reference and target.

For each recording, we use SIFT~\cite{lowe2004distinctive} to identify the video frame with the most valid matches to its cover photo and select its eight temporal neighbors to form a nine-frame low-quality (LQ) sequence. We align the cover photo to the target frame using a RANSAC-estimated homography~\cite{fischler1981random} to generate the ground truth (GT). All images are adjusted to a $4{:}3$ or $3{:}4$ aspect ratio and resized using area interpolation. GT and Ref are resized to $1024\times768$ or $768\times1024$, while LQ frames are resized to $512\times384$ or $384\times512$. The LQ frames are extracted directly from real videos rather than synthetically degraded. We split the dataset by group into 428 training groups (1,284 samples) and 107 test groups (321 samples), preventing overlap between subsets.

\section{Dataset Implementation Details}
\label{sec:supp_dataset}

We resize the high-resolution cover image and video frames to a common resolution for feature matching, capping the longer side at 640 pixels by default. We extract SIFT features from grayscale images with the feature-count parameter set to 2,000, then perform two-nearest-neighbor matching using a brute-force matcher and the $L_2$ distance. A match is valid if it passes Lowe's ratio test, $d_1 < 0.75d_2$. The video frame with the most valid matches is selected as the center frame to be restored. We estimate a homography from the high-resolution cover image to the center frame using RANSAC, with a reprojection threshold of 3 pixels at the matching resolution. We require at least 10 valid matches and 8 inliers. We first resize the high-resolution cover image to the ground-truth (GT) output resolution using area interpolation. After converting the estimated homography to this resolution, we warp the resized cover image using bicubic interpolation to construct the GT in the center-frame coordinate system.

\begin{figure}
    \centering
    \includegraphics[width=\linewidth]{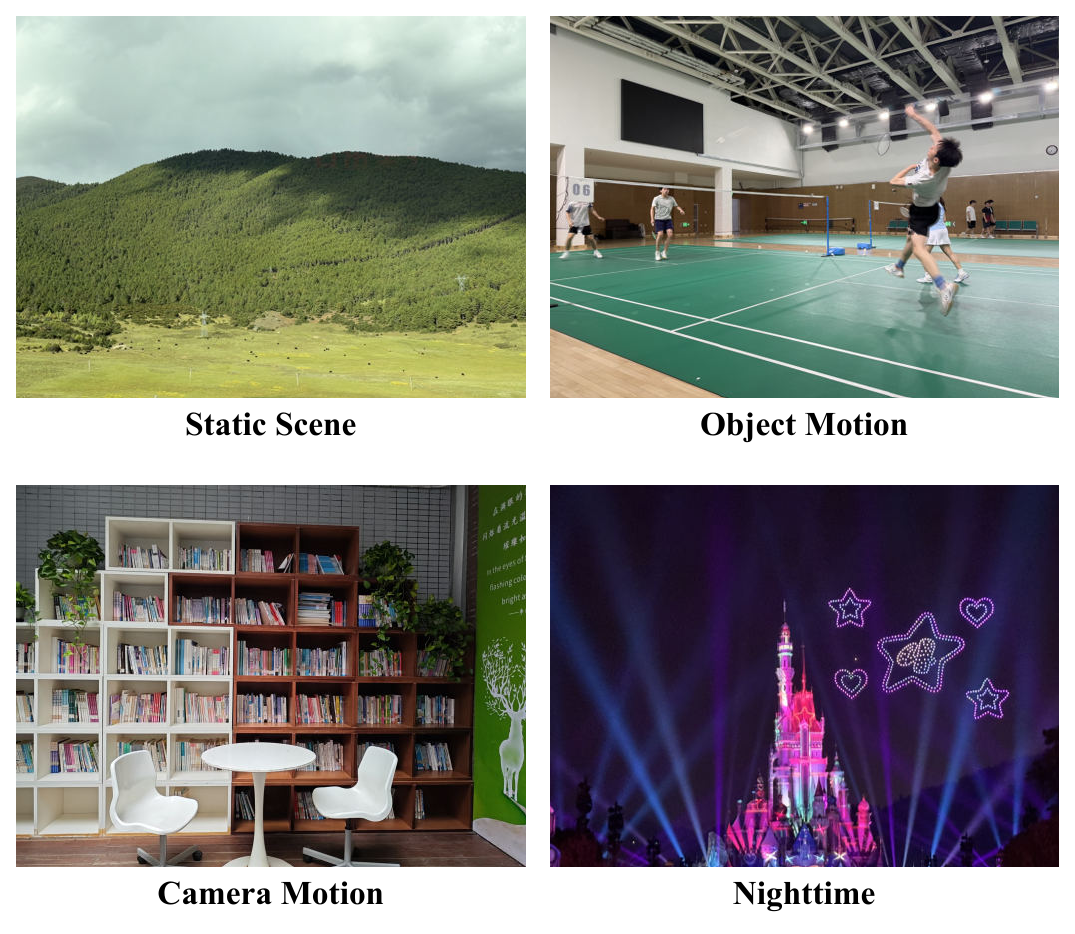}
\caption{Dataset alignment overlays. GT images are downsampled to the input resolution using area interpolation, then blended with the input frames (0.5 each).}
    \label{fig:supp_dataset_alignment}
\end{figure}

To visualize the resulting correspondence, we downsample each saved GT image to the input resolution using area interpolation and blend it with the input frame using equal weights of 0.5. Figure~\ref{fig:supp_dataset_alignment} shows representative overlays for static scenes, object motion, camera motion, and nighttime captures. These examples illustrate global spatial correspondence, while local discrepancies may remain due to non-rigid motion, parallax, and occlusion.

\begin{figure*}[t]
    \centering
    \includegraphics[width=\textwidth]{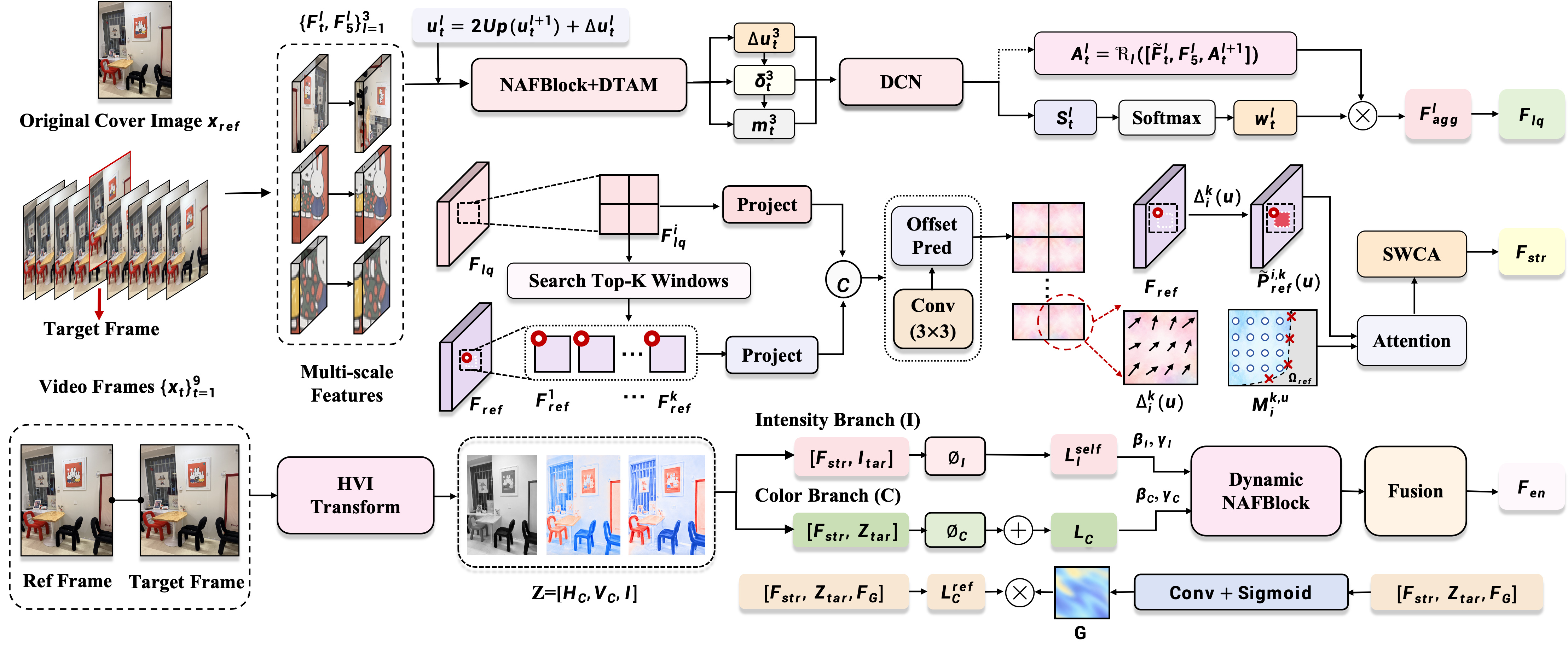}
\caption{Overview of the proposed LiveMoRe framework. It progressively resolves temporal misalignment, refines reference correspondences through learned sampling offsets, and decouples intensity and color modulation for Live Photo enhancement.}
    \label{fig:overview}
\end{figure*}

\section{LiveMoRe Framework}

As illustrated in \cref{fig:overview}, we propose a Motion-aware Reference Refinement Network (LiveMoRe) for Live Photo enhancement. Given nine consecutive low-quality frames $\{X_t\}_{t=1}^{9}$, where $X_t\in\mathbb{R}^{3\times h\times w}$, and a high-quality reference image $X_{\mathrm{ref}}\in\mathbb{R}^{3\times H\times W}$, LiveMoRe restores the center frame as a high-resolution image. 

\subsection{Multi-scale Temporal Alignment and Fusion}

Camera and object motion introduce spatial misalignment between neighboring and the target frame. Large displacements require coarse-scale motion estimation, while local motion variations demand fine-grained alignment. To address both, MTAF combines coarse-to-fine displacement estimation with deformable sampling refinement, followed by adaptive temporal aggregation. We first resize each video frame to $H/2\times W/2$ and apply $2\times$ PixelUnshuffle to obtain a feature grid at $H/4\times W/4$. A hierarchical encoder then extracts three-level pyramid features $\{F_t^l\}_{l=1}^{3}$, where $l=1$ denotes the finest scale. A separate reference encoder extracts $F_{\mathrm{ref}}$ at the same spatial resolution as $F_t^1$ to support subsequent reference matching and texture transfer.

\noindent\textbf{Coarse-to-fine Motion Alignment.}
We align each neighboring frame to the center frame by estimating a two-dimensional displacement field and residual sampling offsets at multiple scales. The displacement field models the primary motion, while the residual offsets refine local sampling positions. At each scale, we concatenate the neighboring features, target features, their difference, and the propagated displacement from the coarser scale. The concatenated features are processed by NAFBlock~\cite{chen2022simple} and a Differential Transposed Attention Module (DTAM)~\cite{yu2026omoblur}. 
A displacement head predicts the motion increment $\Delta u_t^l$, while a joint sampling head predicts residual offsets $\delta_t^l$ and modulation masks $m_t^l$.

Starting from the coarsest scale with zero displacement initialization, we progressively update the displacement field and align neighboring features using modulated deformable convolution~\cite{zhu2019deformable}:
\begin{equation}
\begin{aligned}
u_t^l &= 2\operatorname{Up}(u_t^{l+1})+\Delta u_t^l,
\quad l=2,1,\\
\widetilde{F}_t^l &=
\operatorname{DCN}\left(
F_t^l;\mathcal{B}(u_t^l)+\delta_t^l,m_t^l
\right),
\end{aligned}
\end{equation}
where $\operatorname{Up}$ denotes bilinear upsampling, and $\mathcal{B}$ expands the displacement field into base sampling offsets for deformable convolution. The residual offsets $\delta_t^l$ refine sampling positions, while $m_t^l$ modulates the sampled features. This design combines coarse motion estimation with local sampling refinement to handle spatially varying motion.

\noindent\textbf{Adaptive Temporal Fusion.}
After alignment, we generate frame candidates from the aligned neighboring and target features, and predict spatially adaptive aggregation weights via temporal Softmax. The fused features are computed as
$F_{\mathrm{agg}}^l = \sum_{t=1}^{9} w_t^l \odot A_t^l$,
where $\sum_{t=1}^{9} w_t^l = 1$.
The aggregated features are progressively fused across scales to obtain $F_{\mathrm{temp}}$, which is combined with the target features through residual fusion:
$F_{\mathrm{lq}} = F_{\mathrm{tar}} + \eta F_{\mathrm{temp}}$,
where $\eta = 0.1$.
This design preserves the target structure while incorporating complementary temporal information. 

\subsection{Reference Texture Aggregation}
The high-quality reference image provides fine textures, but viewpoint changes and object motion introduce spatial discrepancies with the target frame. Window-based retrieval identifies similar reference regions but cannot guarantee accurate local correspondences. Even within a visually similar window, local misalignment may cause textures to be transferred to incorrect locations, introducing artifacts in the restored image. To address this issue, we introduce a Reference Texture Aggregation (RTA) module that refines the sampling positions within retrieved reference windows before texture transfer.

\noindent\textbf{Reference Retrieval and Local Refinement.}
Following~\cite{lou2026perceiving}, we divide $F_{\mathrm{lq}}$ into non-overlapping $p\times p$ query windows and retrieve the top-$K$ reference candidates using normalized feature similarity. 
We set $p=8$ and $K=3$.
For each retrieved candidate, we spatially expand the projected target descriptor and concatenate it with the surrounding reference features. A convolutional predictor estimates two-dimensional sampling offsets $\Delta_i^k$, whose range is constrained by $\operatorname{Tanh}$. We then resample the original reference features using bilinear interpolation:
\begin{equation}
\widetilde P_{\mathrm{ref}}^{i,k}(u)
=F_{\mathrm{ref}}\big(o_i^k+u+\Delta_i^k(u)\big),
\end{equation}
where $o_i^k$ denotes the origin of the $k$th reference candidate for query window $i$, $u$ is the local window coordinate, and $\Delta_i^k(u)$ represents the predicted sampling offset. 

\noindent\textbf{Reference Texture Aggregation.}
We employ Similar-Window Cross-Attention (SWCA)~\cite{lou2026perceiving} to aggregate the refined reference features. The target features serve as queries, while the aligned candidates are concatenated along the token dimension to form keys and values. An additive validity mask assigns zero to valid sampling positions and $-\infty$ to out-of-bound positions, excluding invalid reference features from attention. The aggregated features are then projected and combined with the target-window projection $X_{\mathrm{base}}$ to obtain $F_{\mathrm{tex}}$. When all reference samples are invalid, $X_{\mathrm{base}}$ is used directly. Finally, we integrate the target features, temporal features, and reference textures through convolution and NAFBlock:
\begin{equation}
F_{\mathrm{str}}=F_{\mathrm{lq}}+\eta\Phi_{\mathrm{fuse}}
\left([F_{\mathrm{lq}},F_{\mathrm{temp}},F_{\mathrm{tex}}]\right),
\end{equation}
where $\Phi_{\mathrm{fuse}}$ denotes the feature fusion module and $\eta=0.1$. The outputs combine temporal information with refined reference textures for subsequent photometric modulation.

\subsection{HVI Dual-branch Photometric Modulation}
After temporal fusion and reference texture transfer, the fused features still contain brightness and color discrepancies between the target frame and the reference image. To address this, we introduce an HVI Dual-branch Photometric Modulation (HDPM) module that performs intensity and color adjustment through separate conditional branches. 

\noindent\textbf{HVI Conditioning.}
Following~\cite{yan2025hvi}, we convert the target and reference images from RGB to HVI space. Given the normalized hue $h$, saturation $s$, and intensity $I=\max(R,G,B)$, the HVI color components are defined as:
\begin{equation}
\begin{aligned}
H_c &= r(I)s\cos(2\pi h), \quad V_c = r(I)s\sin(2\pi h),
\end{aligned}
\end{equation}
where $r(I) = \left(\sin\frac{\pi I}{2}+\varepsilon\right)^{\kappa}$ denotes the intensity color radius and $\kappa=0.2$ is a fixed exponent. The resulting HVI representation is denoted as $Z=[H_c,V_c,I]$. Both branches take the complete fused features $F_{\mathrm{str}}$ as input. The intensity branch is conditioned on the target intensity $I_{\mathrm{tar}}$, while the color branch uses the target HVI representation $Z_{\mathrm{tar}}$. Their initial features are computed as:
\begin{equation}
U_I^0=\phi_I([F_{\mathrm{str}},I_{\mathrm{tar}}]), \quad U_C^0=\phi_C([F_{\mathrm{str}},Z_{\mathrm{tar}}]),
\end{equation}
where $\phi_I$ and $\phi_C$ denote convolutional projections.

\noindent\textbf{Reference-guided Modulation.}
We predict self-modulation parameters $L_I^{\mathrm{self}}$ and $L_C^{\mathrm{self}}$ from $F_{\mathrm{str}}$ and the target HVI conditions using separate branches. For reference guidance, a shared HVI encoder extracts target and reference conditions, which are combined with $F_{\mathrm{str}}$ and $F_{\mathrm{ref}}$ through projection. Cross-attention produces the refined reference context $F_G$, from which we predict the color correction $L_C^{\mathrm{ref}}$. A spatial gate $G$ is further generated from $F_{\mathrm{str}}$, the target HVI condition, and $F_G$. The final modulation parameters are:
\begin{equation}
L_I = L_I^{\mathrm{self}},\quad
L_C = L_C^{\mathrm{self}} + G \odot L_C^{\mathrm{ref}},
\end{equation}
where $G$ controls reference-guided color modulation.

\noindent\textbf{Dynamic Feature Modulation.}
For each branch $b\in\{I,C\}$, we split the modulation parameters $L_b$ along the channel dimension and apply Tanh and Sigmoid to obtain modulation maps $\beta_b$ and $\gamma_b$, respectively. Each branch contains four DynamicNAFBlocks that share the corresponding modulation maps. Within each block, the two residual subbranches are modulated as:
\begin{equation}
\begin{aligned}
Y_b = U_b+f_{b,1}(U_b)\odot\beta_b,\quad
U_b' = Y_b+f_{b,2}(Y_b)\odot\gamma_b,
\end{aligned}
\end{equation}
where $f_{b,1}$ and $f_{b,2}$ denote the two residual transformations.

Finally, we concatenate the outputs of both branches and fuse them through convolution. A projected residual from $F_{\mathrm{str}}$ is added to obtain the enhanced features $F_{\mathrm{en}}$. An auxiliary RGB prediction head generates a low-resolution output $X_{\mathrm{low}}$ for intermediate supervision.

\begin{table*}[t]
    \centering
    \caption{Full-reference metrics are evaluated on LiveSpectrum-1.6K with GT, while no-reference metrics are evaluated on an additional set of 100 real-world Live Photos without aligned GT. 
    LPRE \cite{lou2026perceiving} denotes the Live Photo Cover Frame Reselection and Enhancement task.
    }
    \label{livespectrum}

    \normalsize
    \setlength{\tabcolsep}{5.2pt}
    \renewcommand{\arraystretch}{1.1}

    \begin{tabular}{l|l|c|cccc|ccc}
        \hline
        \multirow{2}{*}{\textbf{Category}}
        & \multirow{2}{*}{\textbf{Methods}}
        & \multirow{2}{*}{\textbf{\#Params}}
        & \multicolumn{4}{c|}{\textbf{Full-reference}}
        & \multicolumn{3}{c}{\textbf{No-reference}} \\
        \cline{4-10}

        & &
        & PSNR$\uparrow$
        & SSIM$\uparrow$
        & LPIPS$\downarrow$
        & $\Delta E_{00}\downarrow$
        & MANIQA$\uparrow$
        & MUSIQ$\uparrow$
        & BRISQUE$\downarrow$ \\
        \hline

        SISR
        & SwinIR\cite{liang2021swinir} & 8.05M
        & 27.5130
        & \underline{0.8497}
        & 0.1863
        & 4.3052
        & 0.3065
        & 59.6066
        & 39.0303 \\
        \hline

        \multirow{3}{*}{BurstSR}
        & BIPNet\cite{dudhane2022burst} & 1.76M
        & 26.6602
        & 0.8003
        & 0.2872
        & 4.5033
        & 0.2743
        & 45.6967
        & 46.1378 \\

        & Burstormer\cite{dudhane2023burstormer} & 1.56M
        & 26.3642
        & 0.7779
        & 0.3003
        & 4.5600
        & 0.2716
        & 46.7827
        & 43.8888 \\

        & BurstM\cite{kang2024burstm} & 13.4M
        & 26.1171
        & 0.7706
        & 0.3032
        & 4.7396
        & 0.2636
        & 47.0510
        & 42.0649 \\
        \hline

        \multirow{3}{*}{RefSR}
        & ERVSR\cite{kim2023efficient} & 5.76M
        & 25.6762
        & 0.8121
        & 0.2448
        & 4.3747
        & 0.2924
        & 52.6839
        & 38.3242 \\

        & DATSR\cite{cao2022reference} & 5.58M
        & 25.7880
        & 0.8187
        & 0.1990
        & 4.3166
        & \textbf{0.3084}
        & 59.1080
        & 40.1472 \\

        & MRefSR\cite{zhang2023lmr} & 11.8M
        & 25.9517
        & 0.8215
        & \underline{0.1857}
        & 4.2472
        & 0.3052
        & \textbf{60.5595}
        & 38.7540 \\
        \hline

        \multirow{2}{*}{LPRE}
        & LPENet\cite{lou2026perceiving} & 5.06M
        & \underline{27.5731}
        & 0.8459
        & 0.1952
        & \underline{4.2471}
        & 0.2995
        & 58.1965
        & \underline{38.1172} \\

        & \textbf{Ours} & 4.69M
        & \textbf{27.9070}
        & \textbf{0.8508}
        & \textbf{0.1834}
        & \textbf{4.0659}
        & \textbf{0.3084}
        & \underline{59.8124}
        & \textbf{37.5223} \\
        \hline
    \end{tabular}
\end{table*}

\subsection{Training Strategy}
\label{sec:training}

We train LiveMoRe in an end-to-end manner using nine consecutive low-quality video frames and a high-quality reference image to reconstruct the target frame. All experiments are conducted on a single NVIDIA RTX 4090 GPU. We adopt the Adam optimizer~\cite{DBLP:journals/corr/KingmaB14} with $\beta_1=0.9$, $\beta_2=0.99$, and no weight decay. The batch size is set to 1, and the model is trained for 100K iterations. The initial learning rate is $3\times10^{-4}$ and gradually decreases to $4\times10^{-6}$. We employ BF16 mixed precision and gradient clipping with a maximum norm of 1.0. Random horizontal and vertical flips and rotations by multiples of $90^\circ$ are applied consistently to the LQ frames, reference image, and ground truth. The training objective consists of reconstruction loss $\mathcal{L}_{\mathrm{rec}}$, intermediate enhancement loss $\mathcal{L}_{\mathrm{enh}}$, and auxiliary temporal alignment loss $\mathcal{L}_{\mathrm{temp}}$.

\noindent\textbf{Reconstruction Loss.}
We employ an $L_1$ loss to constrain the reconstructed image $X_{\mathrm{sr}}$ against the ground truth $X_{\mathrm{gt}}$:
\begin{equation}
\mathcal{L}_{\mathrm{rec}}=
\|X_{\mathrm{sr}}-X_{\mathrm{gt}}\|_1.
\end{equation}

\noindent\textbf{Intermediate Enhancement Loss.}
We supervise the intermediate output $X_{\mathrm{low}}$ using the downsampled ground truth $X_{\mathrm{gt}\downarrow}$. The loss combines MSE, SSIM~\cite{wang2004image}, VGG perceptual~\cite{simonyan2014very,johnson2016perceptual}, and style~\cite{gatys2016image} losses:
\begin{equation}
\begin{aligned}
\mathcal{L}_{\mathrm{enh}}={}
\lambda_1\mathcal{L}_{\mathrm{MSE}}+
\lambda_2\mathcal{L}_{\mathrm{SSIM}}
+\lambda_3\mathcal{L}_{\mathrm{per}}+
\lambda_4\mathcal{L}_{\mathrm{style}}.
\end{aligned}
\end{equation}

\noindent\textbf{Auxiliary Temporal Alignment Loss.}
We introduce self-supervised photometric consistency to guide multi-scale displacement estimation. The loss measures the differences between warped neighboring frames and the target frame using consistency weighting. We further impose spatial smoothness, boundary, and residual offset regularization:
\begin{equation}
\begin{aligned}
\mathcal{L}_{\mathrm{temp}}={}
\lambda_p\mathcal{L}_{\mathrm{photo}}+
\lambda_s\mathcal{L}_{\mathrm{smooth+bound}}
+\lambda_o\mathcal{L}_{\mathrm{offset}}.
\end{aligned}
\end{equation}
All auxiliary terms are averaged across scales without requiring ground-truth motion annotations. The overall training objective is formulated as:
$\mathcal{L}_{\mathrm{all}}=
\mathcal{L}_{\mathrm{rec}}+
\mathcal{L}_{\mathrm{enh}}+
\mathcal{L}_{\mathrm{temp}}.$

\section{Experiments}
\label{sec:experiments}
\subsection{Datasets and Evaluation Metrics}
\label{sec:datasets_metrics}
We evaluate LiveMoRe on LiveSpectrum-1.6K and Live2K~\cite{lou2026perceiving} under diverse real-world capture conditions. Live2K contains 2,042 Live Photos, with 1,021 samples captured using iPhone devices and another 1,021 using OPPO devices. The cover/video resolutions are $4032\times3024$/$1920\times1440$ and $4096\times3072$/$1728\times1296$, respectively. We adopt PSNR, SSIM~\cite{wang2004image}, and LPIPS~\cite{zhang2018unreasonable} to evaluate reconstruction quality. PSNR and SSIM are computed on the Y channel of YCbCr, while LPIPS is measured on RGB images using a pretrained AlexNet. 
We use CIEDE2000 ($\Delta E_{00}$)~\cite{sharma2005ciede2000}
to measure the perceptual color difference between restored and
ground-truth images.
We further employ MANIQA~\cite{yang2022maniqa}, MUSIQ~\cite{ke2021musiq}, and BRISQUE~\cite{mittal2012no} for no-reference quality assessment.

\subsection{Comparison with Existing Methods}
\label{sec:comparisons}
\textbf{Compared methods.} We compare LiveMoRe with representative methods for single-image, burst, and reference-based super-resolution. These include SwinIR~\cite{liang2021swinir}; BIPNet~\cite{dudhane2022burst}, Burstormer~\cite{dudhane2023burstormer}, and BurstM~\cite{kang2024burstm}; and ERVSR~\cite{kim2023efficient}, DATSR~\cite{cao2022reference}, and MRefSR~\cite{zhang2023lmr}. We also compare against the Live2K baseline LPENet~\cite{lou2026perceiving} developed for Live Photo cover reselection and enhancement. The Live Photo restoration method LiveMoments~\cite{xue2026livemoments} has approximately 4.27 billion parameters. We do not include it in our experimental comparisons because our work focuses on parameter-efficient Live Photo restoration. For the quantitative comparison on LiveSpectrum-1.6K, all models are retrained on its training set and evaluated on the same test set.

\begin{figure*}[t]
    \centering
    \includegraphics[width=\textwidth]{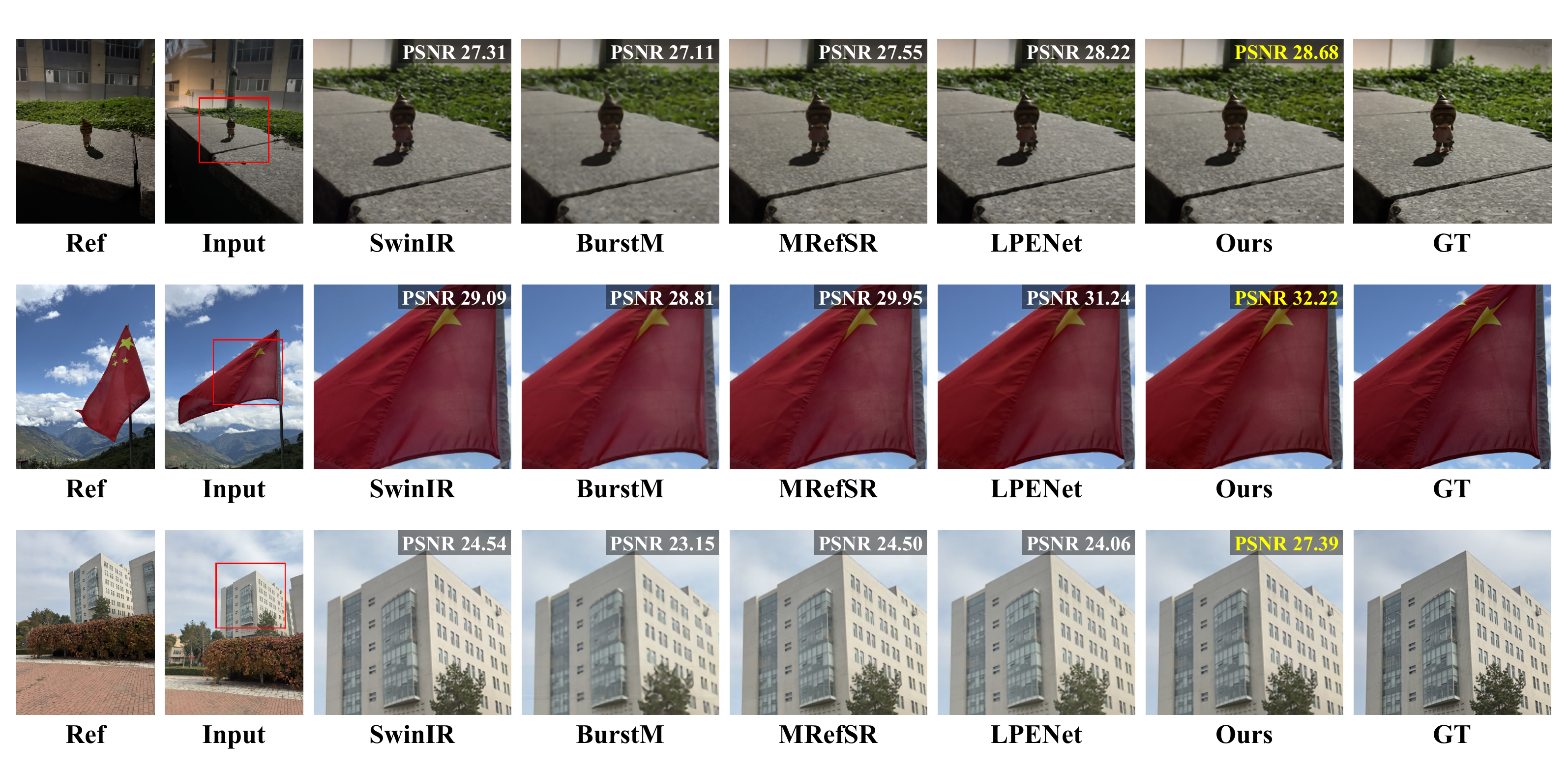}
    \caption{Visual comparison of our method with state-of-the-art methods on the LiveSpectrum-1.6K dataset. }
    \label{fig:comparison}
\end{figure*}

\noindent\textbf{Results and Visual Comparison on LiveSpectrum-1.6K.}
As shown in \cref{livespectrum}, LiveMoRe achieves the best performance across all four full-reference metrics among the compared methods with available results, reaching 27.9070~dB PSNR, 0.8508 SSIM, and 0.1834 LPIPS. The lowest $\Delta E_{00}$ indicates that our method achieves the best perceptual color fidelity among the compared methods. Compared with LPENet, LiveMoRe improves PSNR by 0.3339~dB and SSIM by 0.0049, while reducing LPIPS by 0.0118. Meanwhile, LiveMoRe requires only 4.69M parameters, approximately 7.3\% fewer than the 5.06M parameters of LPENet. Compared with SwinIR, LiveMoRe achieves a 0.3940~dB PSNR improvement and a 0.0029 reduction in LPIPS. These improvements highlight the benefits of jointly exploiting temporal and reference information. LiveMoRe aligns neighboring frames to aggregate complementary details, refines local reference correspondences for texture transfer, and adjusts intensity and color using the fused features. LiveMoRe thus improves reconstruction quality while using fewer parameters than LPENet.

As shown in \cref{fig:comparison}, the visual comparisons further illustrate the reconstruction quality of LiveMoRe. In the nighttime scene, our method recovers surface textures and object details that closely resemble the GT. In the second example, the restored flag has a red tone closer to the GT, while retaining the visible fabric folds. In the third example, the tree in the lower-right corner also shows a color tone closer to the GT. These results demonstrate the ability of LiveMoRe to recover fine details and preserve color fidelity under different lighting conditions.

\begin{figure*}[t]
    \centering
    \includegraphics[width=\textwidth]{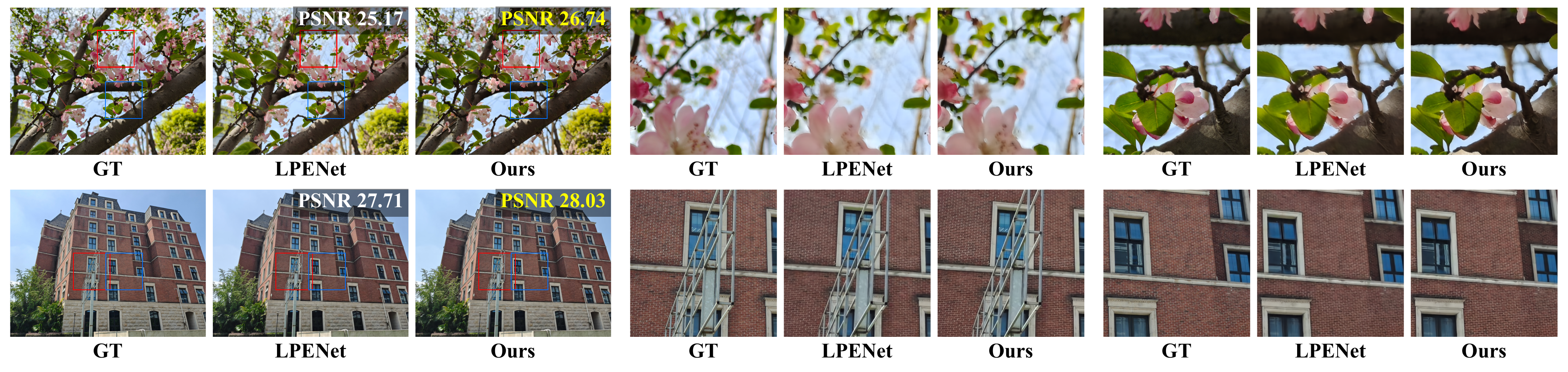}
    \caption{Visual comparison of our method with LPENet on the Live2K dataset.}
    \label{fig:comparison2}
\end{figure*}

\begin{table}[t]
    \centering
    \caption{Performance comparison between LiveMoRe and LPENet
    on the Live2K dataset.$^{*}$ denotes results reproduced by us.}
    \label{tab:apple_oppo_ablation}

    \small
    \setlength{\tabcolsep}{3pt}
    \renewcommand{\arraystretch}{1.15}

    \begin{tabular*}{\linewidth}{
        @{\extracolsep{\fill}}lcccccc@{}
    }
        \toprule
        \multirow{2}{*}{Method}
        & \multicolumn{3}{c}{iPhone}
        & \multicolumn{3}{c}{OPPO} \\
        \cmidrule(lr){2-4}
        \cmidrule(lr){5-7}

        & PSNR$\uparrow$
        & SSIM$\uparrow$
        & LPIPS$\downarrow$
        & PSNR$\uparrow$
        & SSIM$\uparrow$
        & LPIPS$\downarrow$ \\
        \midrule

        LPENet$^{*}$ 
        & 26.1295 & 0.8392 & 0.2463
        & 27.0273 & 0.8449 & 0.2528 \\

        Ours
        & \textbf{26.2906}
        & \textbf{0.8419}
        & \textbf{0.2392}
        & \textbf{27.2235}
        & \textbf{0.8514}
        & \textbf{0.2471} \\
        \bottomrule
    \end{tabular*}

\end{table}

\begin{table}[t]
    \centering
    \caption{Performance comparison on the LiveSpectrum-1.6K test set
    using models trained on the iPhone and OPPO subsets.}
    \label{tab:live1.6k_evaluation}

    \small
    \setlength{\tabcolsep}{3pt}
    \renewcommand{\arraystretch}{1.15}

    \begin{tabular*}{\linewidth}{
        @{\extracolsep{\fill}}lcccc@{}
    }
        \toprule
        \multirow{2}{*}{Method}
        & \multicolumn{2}{c}{iPhone-trained}
        & \multicolumn{2}{c}{OPPO-trained} \\
        \cmidrule(lr){2-3}
        \cmidrule(lr){4-5}

        & PSNR$\uparrow$
        & SSIM$\uparrow$
        & PSNR$\uparrow$
        & SSIM$\uparrow$ \\
        \midrule

        LPENet
        & 22.5075 & 0.7634
        & 24.4779 & 0.7858 \\

        Ours
        & \textbf{22.7287}
        & \textbf{0.7784}
        & \textbf{25.1370}
        & \textbf{0.8164} \\
        \bottomrule
    \end{tabular*}

\end{table}

\begin{table*}[t]
    \centering

    \begin{minipage}[t]{0.49\textwidth}
        \vspace{0pt}
        \centering
        \caption{Ablation study on multi-frame and reference inputs.}
        \label{tab:input_ablation}

        \small
        \setlength{\tabcolsep}{4pt}
        \renewcommand{\arraystretch}{1}

        \begin{tabular*}{\linewidth}{
            @{\hspace{12pt}\extracolsep{\fill}}
            ccccc
            @{\hspace{12pt}}
        }
            \toprule
            Multi-frame & Reference
            & PSNR$\uparrow$ & SSIM$\uparrow$ & $\Delta E_{00}\downarrow$ \\
            \midrule
            \xmark & \cmark
            & 27.7169 & 0.8492 & 4.2064 \\

            \cmark & \xmark
            & 27.7562 & 0.8506 & 4.1169\\
            \midrule
            \cmark & \cmark
            & \textbf{27.9070} & \textbf{0.8508} & \textbf{4.0659} \\
            \bottomrule
        \end{tabular*}
    \end{minipage}
    \hfill
    \begin{minipage}[t]{0.49\textwidth}
        \vspace{0pt}
        \centering
        \caption{Ablation study on MTAF, LR, and HDPM components.}
        \label{tab:module_ablation}

        \small
        \setlength{\tabcolsep}{4pt}
        \renewcommand{\arraystretch}{1}

        \begin{tabular*}{\linewidth}{
            @{\hspace{12pt}\extracolsep{\fill}}
            cccccc
            @{\hspace{12pt}}
        }
            \toprule
            MTAF & LR & HDPM
            & PSNR$\uparrow$ & SSIM$\uparrow$ & $\Delta E_{00}\downarrow$\\
            \midrule
            TSA & \cmark & \cmark
            & 27.7036 & 0.8497 & 4.1801\\

            \cmark & \xmark & \cmark
            & 27.8233 & 0.8503 & 4.1094 \\

            \cmark & \cmark & Conv.
            & 27.7870 & 0.8500 & 4.1102\\
            \midrule
            \cmark & \cmark & \cmark
            & \textbf{27.9070} & \textbf{0.8508} & \textbf{4.0659} \\
            \bottomrule
        \end{tabular*}
    \end{minipage}
\end{table*}

\noindent\textbf{Results and Visual Comparison on Live2K.}
To further evaluate the effectiveness of LiveMoRe, we separately retrain LiveMoRe and LPENet on the iPhone and OPPO subsets of Live2K. As reported in \cref{tab:apple_oppo_ablation}, LiveMoRe achieves 26.2906~dB PSNR, 0.8419 SSIM, and 0.2392 LPIPS on the iPhone subset, outperforming LPENet by 0.1611~dB in PSNR and 0.0027 in SSIM, with a 0.0071 reduction in LPIPS. On the OPPO subset, LiveMoRe achieves 27.2235~dB PSNR, 0.8514 SSIM, and 0.2471 LPIPS, improving PSNR by 0.1962~dB and SSIM by 0.0065 while reducing LPIPS by 0.0057. The consistent improvements across both subsets demonstrate the effectiveness of LiveMoRe under different device-specific imaging conditions. 

The visual comparisons on Live2K in \cref{fig:comparison2} highlight LiveMoRe's improvements over LPENet in color fidelity and detail recovery. In the first crop of the flower scene, LiveMoRe restores the color of the flower bud on the left more closely to the GT. In the second crop, the veins on both leaves are more clearly defined. In the building scene, LiveMoRe recovers clearer brick textures in both crops, with more distinct boundaries between individual bricks.

\noindent\textbf{Cross-Dataset Generalization Evaluation.}
To evaluate the generalization ability of LiveMoRe, we directly transfer models trained on the iPhone and OPPO subsets of Live2K to LiveSpectrum-1.6K without fine-tuning. Compared with Live2K, which primarily contains daytime scenes with relatively limited motion and viewpoint variations, LiveSpectrum-1.6K presents a more challenging evaluation setting with diverse devices, complex motions, and varying illumination conditions, including nighttime scenes. As shown in \cref{tab:live1.6k_evaluation}, LiveMoRe consistently outperforms LPENet under both training settings, achieving PSNR improvements of 0.22 dB and 0.66 dB, respectively. These results demonstrate the strong generalization ability of LiveMoRe, highlighting its robustness to unseen motion patterns, scene variations, and illumination conditions.

\subsection{Real-World Evaluation}
\label{sec:real_world}

While the paired benchmark uses references from separate recordings to avoid ground-truth leakage, practical Live Photo enhancement naturally uses the original cover as the reference. To evaluate this setting, we collect 100 additional Live Photos under varied lighting and motion conditions. For each recording, we randomly select a video frame as the target and use its four preceding and four following frames to form a nine-frame input sequence. The original cover serves as the reference, and models trained on LiveSpectrum-1.6K are directly applied without fine-tuning. Since aligned high-resolution ground truth is unavailable for these randomly selected frames, we adopt no-reference quality metrics for evaluation.

As shown in \cref{livespectrum}, LiveMoRe achieves the lowest BRISQUE score of 37.5223 and a joint-best MANIQA score of 0.3084. It also outperforms LPENet and SwinIR in MUSIQ, while remaining slightly below MRefSR. These results demonstrate the competitive perceptual quality of LiveMoRe in practical Live Photo enhancement scenarios.

\begin{figure*}[!t]
  \centering
  \includegraphics[width=\textwidth]{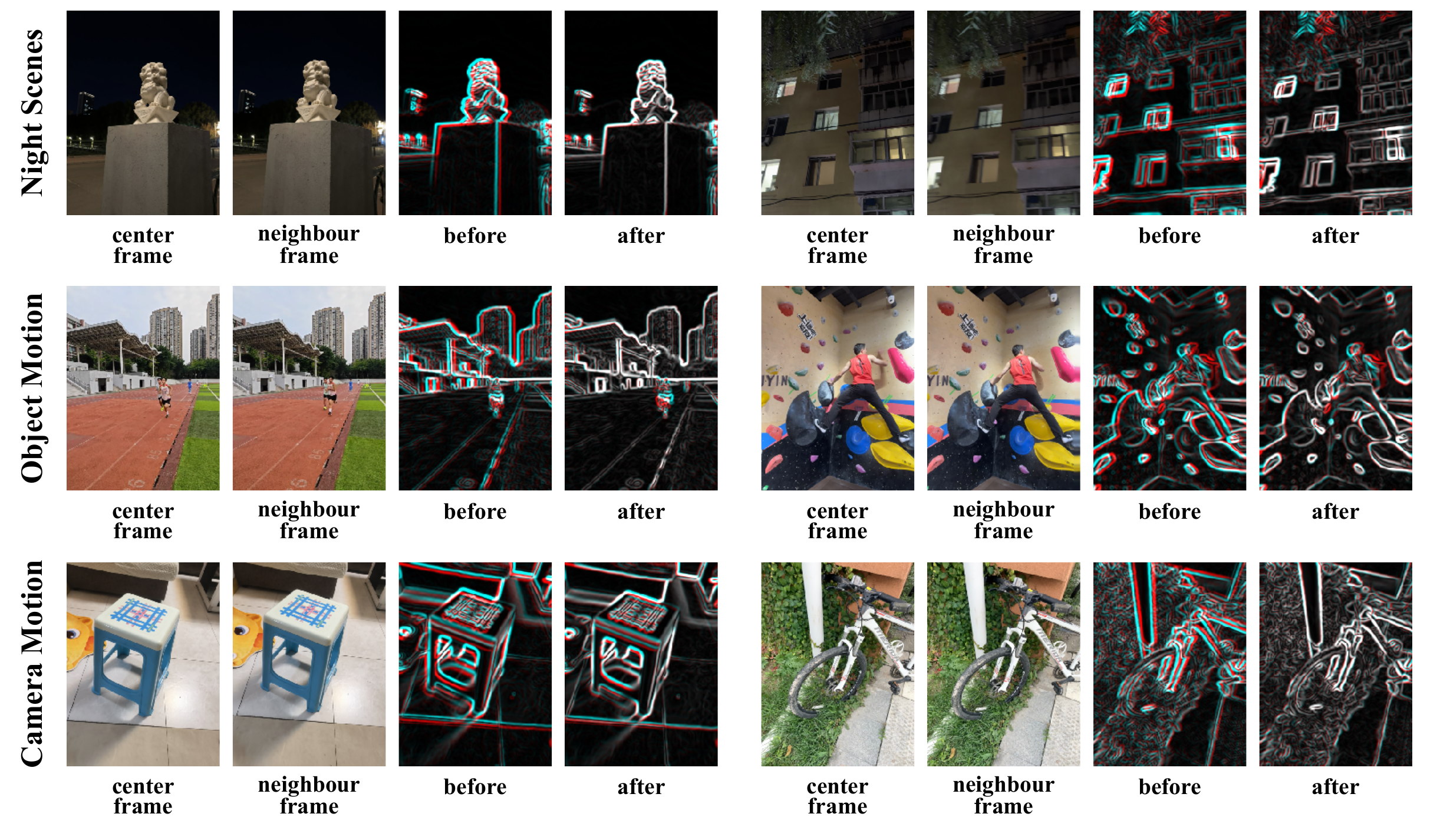}
  \caption{\textbf{Temporal alignment visualization.} Red and cyan denote center-frame and neighboring-frame contours; white indicates overlap. The before and after overlays use identical contour extraction and display scaling. They show resampling with LiveMoRe's primary motion field, not the complete deformable-convolution output.}
  \label{fig:supp_temporal_alignment}
\end{figure*}

\subsection{Ablation Studies}
\label{sec:ablations}

\noindent\textbf{Contributions of Neighboring Frames and Reference Images.}
We investigate the contributions of temporal and reference information by removing neighboring frames or the reference image from LiveMoRe. As shown in \cref{tab:input_ablation}, using only the target frame and reference image achieves 27.7169~dB PSNR and 0.8492 SSIM, while using only the multi-frame sequence achieves 27.7562~dB and 0.8506, respectively. Combining both sources improves the performance to 27.9070~dB PSNR and 0.8508 SSIM, outperforming the two variants by 0.1901 and 0.1508~dB in PSNR, respectively. These results demonstrate the complementary roles of temporal and reference information. Neighboring frames provide additional observations of the target scene, while the high-quality reference offers finer textures and appearance cues. Their joint use enables LiveMoRe to achieve better reconstruction quality than either source alone. 

\noindent\textbf{Multi-scale Temporal Alignment and Fusion.}
To evaluate the effectiveness of MTAF, we replace it with TSA~\cite{wang2019edvr} while keeping the remaining modules unchanged. As shown in \cref{tab:module_ablation}, this replacement reduces PSNR and SSIM to 27.7036~dB and 0.8497, representing decreases of 0.2034~dB and 0.0011 compared with the full model. These results demonstrate the advantage of MTAF over TSA for temporal feature aggregation. Unlike TSA, MTAF combines coarse-to-fine displacement estimation with local deformable sampling to refine inter-frame correspondences before aggregating neighboring features. 

\noindent\textbf{Local Reference Alignment Refinement.}
To evaluate the effectiveness of local refinement (LR), we remove this component while retaining reference retrieval and texture aggregation. As shown in \cref{tab:module_ablation}, PSNR decreases from 27.9070 to 27.8233~dB, while SSIM drops from 0.8508 to 0.8503. These results indicate that window-level retrieval alone cannot fully resolve local spatial discrepancies. By refining sampling positions within retrieved windows, the proposed module improves reference correspondence and facilitates more accurate texture transfer. This refinement addresses cases where a retrieved window is visually similar to the target but contains locally displaced structures.

\noindent\textbf{HVI-based Dual-branch Photometric Modulation.}
To evaluate the effectiveness of HDPM, we replace it with a standard convolutional module while keeping the remaining components unchanged. As shown in \cref{tab:module_ablation}, this replacement leads to a 0.1200~dB decrease in PSNR. The result demonstrates the benefit of HVI-conditioned modulation over conventional convolutional processing. HDPM employs separate intensity and color branches, with modulation parameters derived from target conditions and spatially gated reference guidance. Specifically, target conditions guide intensity adjustment, while spatially gated reference cues guide color correction. This design enables adaptive photometric adjustment of the fused features, contributing to improved reconstruction quality.

\begin{figure*}[!t]
  \centering
  \includegraphics[width=\textwidth]{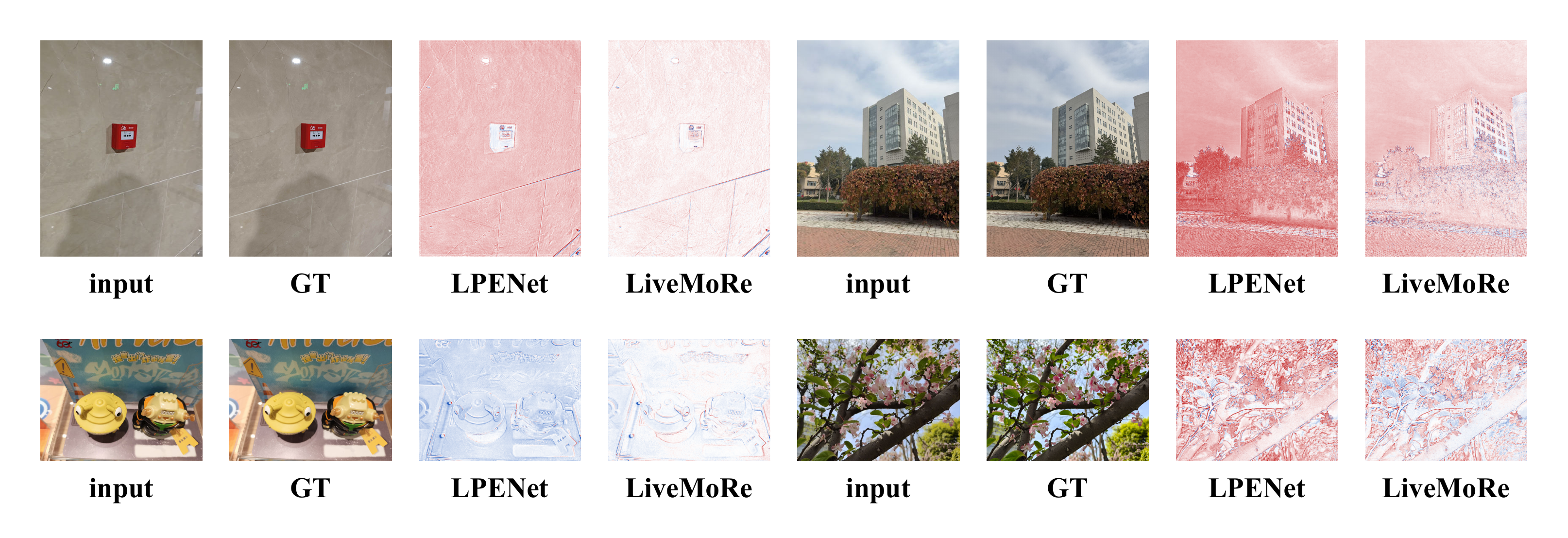}
  \caption{\textbf{Signed luminance errors relative to GT.} LPENet and LiveMoRe are compared on LiveSpectrum and Live2K using a shared color scale of $[-0.15,\,0.15]$. Red indicates overestimated luminance, blue indicates underestimated luminance, and white indicates negligible luminance error.}
  \label{fig:supp_luminance_errors}
\end{figure*}

\section{Additional Visual Results}
\label{sec:supp_visuals}

\noindent\textbf{Effectiveness of temporal alignment.}
Object and camera motion misalign neighboring frames, making it harder to fuse complementary information. Figure~\ref{fig:supp_temporal_alignment} shows LiveMoRe's motion alignment in night scenes and scenes with object or camera motion. Each example contains the center frame, a neighboring frame, and contour overlays before and after resampling the neighboring frame with the model's predicted primary motion field. Red and cyan indicate the center-frame and neighboring-frame contours, respectively; overlapping contours appear white. Before alignment, the red and cyan contours are visibly separated along building boundaries, object structures, and foreground outlines. Alignment substantially reduces this separation, improving spatial correspondence and providing more consistent inputs for temporal fusion. Residual mismatches around some moving body parts show that complex local motion remains difficult.

\noindent\textbf{Qualitative analysis of luminance restoration.}
Video frames and still photographs often differ in color tone and luminance because they are captured under different imaging conditions. Restoration must therefore correct photometric differences as well as geometric misalignment. RGB couples color and luminance, while HVI separates chromaticity from intensity so that these differences can be modeled and corrected separately. We assess luminance restoration by comparing LPENet and LiveMoRe against GT.

Figure~\ref{fig:supp_luminance_errors} shows signed luminance error maps on LiveSpectrum and Live2K. All maps use the same color scale of $[-0.15,\,0.15]$: red indicates overestimated luminance, blue indicates underestimated luminance, and white indicates luminance close to GT. LPENet noticeably overestimates luminance locally or across the image in the scenes with an indoor stone wall, outdoor buildings and vegetation, and flowering branches against the sky. It underestimates luminance across the tabletop-toy scene. LiveMoRe's error maps are closer to white in the corresponding regions, indicating smaller luminance deviations from GT. Across these four examples, LiveMoRe reduces the mean absolute luminance error (MAE) relative to LPENet by 70.3\%, 42.9\%, 63.6\%, and 26.1\%, respectively.
\section{Conclusion}

In this paper, we propose LiveMoRe, a Motion-aware Reference Refinement Network for Live Photo enhancement. LiveMoRe progressively addresses temporal misalignment, reference texture discrepancies, and photometric inconsistency. Specifically, multi-scale temporal alignment and fusion aggregates complementary information from neighboring frames, while reference texture aggregation refines local correspondences for accurate texture transfer. HVI-based dual-branch modulation further adjusts intensity and color using spatially gated reference guidance. We also introduce LiveSpectrum-1.6K, a real-world Live Photo dataset covering diverse scenes, motion patterns, and illumination conditions. Extensive experiments demonstrate the effectiveness of LiveMoRe in restoring high-quality cover frames under real-world capture conditions.


\bibliographystyle{IEEEtran}
\bibliography{main}

@String(IJCV = {Int. J. Comput. Vis.})

@String(CVPR= {IEEE Conf. Comput. Vis. Pattern Recog.})

@String(ICCV= {Int. Conf. Comput. Vis.})

@String(ECCV= {Eur. Conf. Comput. Vis.})

@String(TIP  = {IEEE Trans. Image Process.})

@String(ICLR = {Int. Conf. Learn. Represent.})

@String(CVPRW= {IEEE Conf. Comput. Vis. Pattern Recog. Worksh.})

@String(IJCV  = {IJCV})

@String(CVPR  = {CVPR})

@String(ICCV  = {ICCV})

@String(ECCV  = {ECCV})

@String(TIP   = {IEEE TIP})

@String(ICLR  = {ICLR})

@String(CVPRW= {CVPRW})

@inproceedings{bhat2021deep,   title={Deep burst super-resolution},   author={Bhat, Goutam and Danelljan, Martin and Van Gool, Luc and Timofte, Radu},   booktitle={CVPR},   pages={9205--9214},   year={2021},   organization={IEEE} }

@inproceedings{cao2022reference,
  title={Reference-based image super-resolution with deformable attention transformer},
  author={Cao, Jiezhang and Liang, Jingyun and Zhang, Kai and Li, Yawei and Zhang, Yulun and Wang, Wenguan and Gool, Luc Van},
  booktitle={ECCV},
  pages={325--342},
  year={2022},
  organization={Springer}
}

@inproceedings{chan2021basicvsr,
  title={Basicvsr: The search for essential components in video super-resolution and beyond},
  author={Chan, Kelvin CK and Wang, Xintao and Yu, Ke and Dong, Chao and Loy, Chen Change},
  booktitle={CVPR},
  pages={4945--4954},
  year={2021},
  organization={IEEE}
}

@inproceedings{chan2022basicvsr++,
  title={Basicvsr++: Improving video super-resolution with enhanced propagation and alignment},
  author={Chan, Kelvin CK and Zhou, Shangchen and Xu, Xiangyu and Loy, Chen Change},
  booktitle={CVPR},
  pages={5962--5971},
  year={2022},
  organization={IEEE}
}

@inproceedings{chen2022simple,
  title={Simple baselines for image restoration},
  author={Chen, Liangyu and Chu, Xiaojie and Zhang, Xiangyu and Sun, Jian},
  booktitle={ECCV},
  pages={17--33},
  year={2022},
  organization={Springer}
}

@inproceedings{chen2023activating,
  title={Activating more pixels in image super-resolution transformer},
  author={Chen, Xiangyu and Wang, Xintao and Zhou, Jiantao and Qiao, Yu and Dong, Chao},
  booktitle={CVPR},
  pages={22367--22377},
  year={2023},
  organization={IEEE}
}

@inproceedings{dudhane2022burst,
  title={Burst image restoration and enhancement},
  author={Dudhane, Akshay and Zamir, Syed Waqas and Khan, Salman and Khan, Fahad Shahbaz and Yang, Ming-Hsuan},
  booktitle={CVPR},
  pages={5749--5758},
  year={2022},
  organization={IEEE}
}

@inproceedings{dudhane2023burstormer,
  title={Burstormer: Burst image restoration and enhancement transformer},
  author={Dudhane, Akshay and Zamir, Syed Waqas and Khan, Salman and Khan, Fahad Shahbaz and Yang, Ming-Hsuan},
  booktitle={CVPR},
  pages={5703--5712},
  year={2023},
  organization={IEEE}
}

@article{fischler1981random,
  title={Random sample consensus: a paradigm for model fitting with applications to image analysis and automated cartography},
  author={Fischler, Martin A and Bolles, Robert C},
  journal={Commun. ACM},
  volume={24},
  number={6},
  pages={381--395},
  year={1981},
  publisher={ACM, New York, NY, USA}
}

@article{guo2024refir,
  title={Refir: Grounding large restoration models with retrieval augmentation},
  author={Guo, Hang and Dai, Tao and Ouyang, Zhihao and Zhang, Taolin and Zha, Yaohua and Chen, Bin and Xia, Shu-tao},
  journal={NeurIPS},
  volume={37},
  pages={46593--46621},
  year={2024}
}

@inproceedings{johnson2016perceptual,
  title={Perceptual losses for real-time style transfer and super-resolution},
  author={Johnson, Justin and Alahi, Alexandre and Fei-Fei, Li},
  booktitle={ECCV},
  pages={694--711},
  year={2016},
  organization={Springer}
}

@inproceedings{kang2024burstm,
  title={Burstm: Deep burst multi-scale sr using fourier space with optical flow},
  author={Kang, EungGu and Lee, Byeonghun and Im, Sunghoon and Jin, Kyong Hwan},
  booktitle={ECCV},
  pages={459--477},
  year={2024},
  organization={Springer}
}

@inproceedings{ke2021musiq,
  title={Musiq: Multi-scale image quality transformer},
  author={Ke, Junjie and Wang, Qifei and Wang, Yilin and Milanfar, Peyman and Yang, Feng},
  booktitle={ICCV},
  pages={5128--5137},
  year={2021},
  organization={IEEE}
}

@inproceedings{kim2023efficient,
  title={Efficient reference-based video super-resolution (ervsr): Single reference image is all you need},
  author={Kim, Youngrae and Lim, Jinsu and Cho, Hoonhee and Lee, Minji and Lee, Dongman and Yoon, Kuk-Jin and Choi, Ho-Jin},
  booktitle={WACV},
  pages={1828--1837},
  year={2023},
  organization={IEEE}
}

@inproceedings{DBLP:journals/corr/KingmaB14,
  author={Diederik P. Kingma and Jimmy Ba},
  title={Adam: A Method for Stochastic Optimization},
  year={2015},
  cdate={1420070400000},
  url={http://arxiv.org/abs/1412.6980},
  booktitle={ICLR (Poster)},
}

@inproceedings{lee2022reference,
  title={Reference-based video super-resolution using multi-camera video triplets},
  author={Lee, Junyong and Lee, Myeonghee and Cho, Sunghyun and Lee, Seungyong},
  booktitle={CVPR},
  pages={17803--17812},
  year={2022},
  organization={IEEE}
}

@inproceedings{li2024contourlet,
  title={Contourlet residual for prompt learning enhanced infrared image super-resolution},
  author={Li, Xingyuan and Liu, Jinyuan and Chen, Zhixin and Zou, Yang and Ma, Long and Fan, Xin and Liu, Risheng},
  booktitle={ECCV},
  pages={270--288},
  year={2024},
  organization={Springer}
}

@inproceedings{li2025difiisr,
  title={Difiisr: A diffusion model with gradient guidance for infrared image super-resolution},
  author={Li, Xingyuan and Wang, Zirui and Zou, Yang and Chen, Zhixin and Ma, Jun and Jiang, Zhiying and Ma, Long and Liu, Jinyuan},
  booktitle={CVPR},
  pages={7534--7544},
  year={2025},
  organization={IEEE}
}

@inproceedings{liang2021swinir,
  title={Swinir: Image restoration using swin transformer},
  author={Liang, Jingyun and Cao, Jiezhang and Sun, Guolei and Zhang, Kai and Van Gool, Luc and Timofte, Radu},
  booktitle={ICCVW},
  pages={1833--1844},
  year={2021},
  organization={IEEE}
}

@inproceedings{lim2017enhanced,
  title={Enhanced deep residual networks for single image super-resolution},
  author={Lim, Bee and Son, Sanghyun and Kim, Heewon and Nah, Seungjun and Lee, Kyoung Mu},
  booktitle={CVPRW},
  pages={1132--1140},
  year={2017},
  organization={IEEE}
}

@inproceedings{lou2026perceiving,
  title={Perceiving Better Moments: Cover Frame Reselection and Enhancement for Live Photos with the Live2K Dataset},
  author={Lou, Junyu and Chen, Kai and You, Weiyi and Zeng, Hui and Zhang, Lei and Gu, Shuhang},
  booktitle={ECCV},
  pages={79--96},
  year={2026},
  organization={Springer}
}

@article{lowe2004distinctive,
  title={Distinctive image features from scale-invariant keypoints},
  author={Lowe, David G},
  journal={IJCV},
  volume={60},
  number={2},
  pages={91--110},
  year={2004},
  publisher={Springer}
}

@article{mittal2012no,
  title={No-reference image quality assessment in the spatial domain},
  author={Mittal, Anish and Moorthy, Anush Krishna and Bovik, Alan Conrad},
  journal={IEEE TIP},
  volume={21},
  number={12},
  pages={4695--4708},
  year={2012},
  publisher={IEEE}
}

@inproceedings{peng2025towards,
  title={Towards realistic data generation for real-world super-resolution},
  author={Peng, Long and Li, Wenbo and Pei, Renjing and Ren, Jingjing and Xu, Jiaqi and Wang, Yang and Cao, Yang and Zha, Zheng-Jun},
  booktitle={ICLR},
  volume={2025},
  pages={55077--55101},
  year={2025}
}

@article{peng2026efficient,
  title={Efficient real-world image super-resolution via adaptive directional gradient convolution},
  author={Peng, Long and Feng, Zhanfeng and Pei, Renjing and Li, Wenbo and Guo, Jiaming and Fu, Xueyang and Wang, Yang and Cao, Yang and Zha, Zheng-Jun},
  journal={IJCV},
  volume={134},
  number={5},
  pages={248},
  year={2026},
  publisher={Springer}
}

@article{sharma2005ciede2000,
  title={The CIEDE2000 color-difference formula: Implementation notes, supplementary test data, and mathematical observations},
  author={Sharma, Gaurav and Wu, Wencheng and Dalal, Edul N},
  journal = {Color Res. Appl.},
  volume={30},
  number={1},
  pages={21--30},
  year={2005},
  publisher={Wiley Online Library}
}

@InProceedings{simonyan2014very,
  author       = "Karen Simonyan and Andrew Zisserman",
  title        = "Very Deep Convolutional Networks for Large-Scale Image Recognition",
  booktitle    = {ICLR},
  year         = "2015",
}

@article{wang2024exploiting,
  title={Exploiting diffusion prior for real-world image super-resolution},
  author={Wang, Jianyi and Yue, Zongsheng and Zhou, Shangchen and Chan, Kelvin CK and Loy, Chen Change},
  journal={IJCV},
  volume={132},
  number={12},
  pages={5929--5949},
  year={2024},
  publisher={Springer}
}

@inproceedings{wang2019edvr,
  title={Edvr: Video restoration with enhanced deformable convolutional networks},
  author={Wang, Xintao and Chan, Kelvin CK and Yu, Ke and Dong, Chao and Loy, Chen Change},
  booktitle={CVPRW},
  pages={1954--1963},
  year={2019},
  organization={IEEE}
}

@inproceedings{wang2021real,
  title={Real-esrgan: Training real-world blind super-resolution with pure synthetic data},
  author={Wang, Xintao and Xie, Liangbin and Dong, Chao and Shan, Ying},
  booktitle={ICCVW},
  pages={1905--1914},
  year={2021},
  organization={IEEE}
}

@article{wang2004image,
  title={Image quality assessment: from error visibility to structural similarity},
  author={Wang, Zhou and Bovik, Alan C and Sheikh, Hamid R and Simoncelli, Eero P},
  journal={IEEE TIP},
  volume={13},
  number={4},
  pages={600--612},
  year={2004},
  publisher={IEEE}
}

@inproceedings{wu2024seesr,
  title={Seesr: Towards semantics-aware real-world image super-resolution},
  author={Wu, Rongyuan and Yang, Tao and Sun, Lingchen and Zhang, Zhengqiang and Li, Shuai and Zhang, Lei},
  booktitle={CVPR},
  pages={25456--25467},
  year={2024},
  organization={IEEE}
}

@inproceedings{xu2025hipandas,
  title={Hipandas: Hyperspectral image joint denoising and super-resolution by image fusion with the panchromatic image},
  author={Xu, Shuang and Zhao, Zixiang and Bai, Haowen and Yu, Chang and Peng, Jiangjun and Cao, Xiangyong and Meng, Deyu},
  booktitle={ICCV},
  pages={12002--12011},
  year={2025},
  organization={IEEE}
}

@inproceedings{
xue2026livemoments,
title={LiveMoments: Reselected Key Photo Restoration in Live Photos via Reference-guided Diffusion},
author={Clara Xue and Zizheng Yan and Zhenning Shi and Yuhang Yu and Jingyu Zhuang and Qi Zhang and Jinwei Chen and Qingnan Fan},
booktitle={ICLR},
year={2026},
url={https://openreview.net/forum?id=02mgFnnfqG}
}

@inproceedings{yan2025hvi,
  title={Hvi: A new color space for low-light image enhancement},
  author={Yan, Qingsen and Feng, Yixu and Zhang, Cheng and Pang, Guansong and Shi, Kangbiao and Wu, Peng and Dong, Wei and Sun, Jinqiu and Zhang, Yanning},
  booktitle={CVPR},
  pages={5678--5687},
  year={2025},
  organization={IEEE}
}

@inproceedings{yang2020learning,
  title={Learning texture transformer network for image super-resolution},
  author={Yang, Fuzhi and Yang, Huan and Fu, Jianlong and Lu, Hongtao and Guo, Baining},
  booktitle={CVPR},
  pages={5790--5799},
  year={2020},
  organization={IEEE}
}

@inproceedings{yang2022maniqa,
  title={Maniqa: Multi-dimension attention network for no-reference image quality assessment},
  author={Yang, Sidi and Wu, Tianhe and Shi, Shuwei and Lao, Shanshan and Gong, Yuan and Cao, Mingdeng and Wang, Jiahao and Yang, Yujiu},
  booktitle={CVPRW},
  pages={1190--1199},
  year={2022},
  organization={IEEE}
}

@inproceedings{yu2026omoblur,
  title={OMoBlur: An Object Motion Blur Dataset and Benchmark for Real-World Local Motion Deblurring},
  author={Yu, Dingchuan and Li, Jiatong and Zhou, Jingwen and Zhuge, Zhengyue and Chen, Yueting and Li, Qi},
  booktitle={CVPR},
  pages={22626--22635},
  year={2026}
}

@inproceedings{zhang2023lmr,
  title={LMR: A large-scale multi-reference dataset for reference-based super-resolution},
  author={Zhang, Lin and Li, Xin and He, Dongliang and Li, Fu and Ding, Errui and Zhang, Zhaoxiang},
  booktitle={ICCV},
  pages={13072--13081},
  year={2023},
  organization={IEEE}
}

@inproceedings{zhang2018unreasonable,
  title={The unreasonable effectiveness of deep features as a perceptual metric},
  author={Zhang, Richard and Isola, Phillip and Efros, Alexei A and Shechtman, Eli and Wang, Oliver},
  booktitle={CVPR},
  pages={586--595},
  year={2018},
  organization={IEEE}
}

@inproceedings{zhang2018residual,
  title={Residual dense network for image super-resolution},
  author={Zhang, Yulun and Tian, Yapeng and Kong, Yu and Zhong, Bineng and Fu, Yun},
  booktitle={CVPR},
  pages={2472--2481},
  year={2018},
  organization={IEEE}
}

@inproceedings{zhang2019image,
  title={Image super-resolution by neural texture transfer},
  author={Zhang, Zhifei and Wang, Zhaowen and Lin, Zhe and Qi, Hairong},
  booktitle={CVPR},
  pages={7974--7983},
  year={2019},
  organization={IEEE}
}

@inproceedings{zhu2019deformable,
  title={Deformable convnets v2: More deformable, better results},
  author={Zhu, Xizhou and Hu, Han and Lin, Stephen and Dai, Jifeng},
  booktitle={CVPR},
  pages={9300--9308},
  year={2019},
  organization={IEEE}
}

@inproceedings{di2025qmambabsr,
  title={Qmambabsr: Burst image super-resolution with query state space model},
  author={Di, Xin and Peng, Long and Xia, Peizhe and Li, Wenbo and Pei, Renjing and Cao, Yang and Wang, Yang and Zha, Zheng-Jun},
  booktitle={CVPR},
  pages={23080--23090},
  year={2025},
  organization={IEEE}
}

@inproceedings{jiang2021robust,
  title={Robust reference-based super-resolution via C 2-matching},
  author={Jiang, Yuming and Chan, Kelvin CK and Wang, Xintao and Loy, Chen Change and Liu, Ziwei},
  booktitle={CVPR},
  pages={2103--2112},
  year={2021},
  organization={IEEE}
}

@inproceedings{gatys2016image,
  title={Image style transfer using convolutional neural networks},
  author={Gatys, Leon A and Ecker, Alexander S and Bethge, Matthias},
  booktitle={CVPR},
  pages={2414--2423},
  year={2016}
}

@article{li2026drfusion,
  title={DRFusion: Drift-Resilient Temporally Consistent Infrared-Visible Video Fusion},
  author={Li, Xingyuan and Xu, Haoyuan and Li, Shulin and Chen, Xiang and Jiang, Zhiying and Liu, Jinyuan},
  journal={arXiv preprint arXiv:2605.25775},
  year={2026}
}

@inproceedings{li2026unifusion,
  title={Unifusion: A unified image fusion framework with robust representation and source-aware preservation},
  author={Li, Xingyuan and Du, Songcheng and Zou, Yang and Xu, HaoYuan and Jiang, Zhiying and Liu, Jinyuan},
  booktitle={Proceedings of the IEEE/CVF Conference on Computer Vision and Pattern Recognition},
  pages={33869--33880},
  year={2026}
}

@article{liu2026degradation,
  title={Degradation-aware Infrared Image Super-Resolution},
  author={Liu, Jinyuan and Zhang, Bin and Zhang, Liming and Xue, Xinwei and Jiang, Zhiying and Li, Xingyuan},
  journal={IEEE Transactions on Image Processing},
  year={2026},
  publisher={IEEE}
}

@article{li2026taskuncertainty,
  title = {Task-Uncertainty-Aware Video Restoration for Time-Varying Unknown Degradations},
  author = {Li, Wenrui and Chen, Hongtao and Zhang, Ruyi and Yang, Zhe and Zuo, Wangmeng and Fan, Xiaopeng},
  journal = {IEEE Transactions on Multimedia},
  volume = {28},
  pages = {18446--18457},
  year = {2026},
  publisher = {Institute of Electrical and Electronics Engineers (IEEE)},
  doi = {10.1109/tmm.2026.3733009},
  issn = {1520-9210},
  url = {http://dx.doi.org/10.1109/tmm.2026.3733009}
}
\end{document}